\documentclass[conference]{IEEEtran}

\usepackage[utf8]{inputenc}
\usepackage[T1]{fontenc}
\usepackage{amsmath,amssymb}
\usepackage{booktabs}
\usepackage{graphicx}
\usepackage{flafter}
\usepackage{algorithm}
\usepackage{algpseudocode}
\usepackage{cite}
\usepackage{url}
\usepackage[hidelinks]{hyperref}

\begin{document}

\title{On Validation-Guided Control of Activation-Aware Iterative Unstructured Pruning: An Empirical Study}

\author{
  \IEEEauthorblockN{Sara Meftah}
  \IEEEauthorblockA{Department of Computer Science\\
  University of Saida Dr.\ Moulay Tahar\\
  Saida, Algeria\\
  \texttt{sara.meftah.dev@gmail.com}}
  \and
  \IEEEauthorblockN{Mohamed Reda Hamou}
  \IEEEauthorblockA{Department of Computer Science\\
  University of Saida Dr.\ Moulay Tahar\\
  Saida, Algeria\\
  \texttt{redamohamed.hamou@univ-saida.dz}}
}

\maketitle

\begin{abstract}
Iterative unstructured pruning must decide both which scalar weights to zero out and how much sparsity to introduce at each step without degrading generalization. This paper presents an empirical audit and comparative evaluation of an iterative procedure combining layer-wise activation-RMS weight scoring with a validation-loss-guided multiplicative controller. The importance score multiplies absolute weight magnitude by an empirical root-mean-square (RMS) statistic of incoming layer activations estimated over up to eight augmented training mini-batches. At each attempt, a proposed fraction of currently active weights is pruned independently within each convolutional and linear layer, followed by four epochs of Adam fine-tuning. A candidate is accepted only when its validation cross-entropy is no greater than the dense reference loss plus $\delta = 0.005$; otherwise, weights and masks are rolled back and the pruning fraction is halved. Across five random seeds on CIFAR-10/SmallCNN, CIFAR-100/SmallCNN, and CIFAR-10/ResNet-18, the primary procedure retains on average $37.21\%$, $45.97\%$, and $68.53\%$ of initial prunable weights with mean test accuracies of $75.21\%$, $43.46\%$, and $91.77\%$, respectively. Controlled comparisons show that matched-epoch cubic polynomial-schedule reimplementations achieve consistently higher test accuracy on both SmallCNN benchmarks ($+0.70$ to $+0.80$ percentage points; unadjusted $95\%$ CIs excluding zero), while an unpruned control receiving the same fine-tuning budget (\textit{Dense-extra}) achieves the highest SmallCNN accuracy ($78.11\%$ and $45.45\%$). On ResNet-18, five-seed accuracy differences are inconclusive, and the controller exhibits extreme seed-level sensitivity in retained weights ($18.44\%$ to $100.00\%$). Furthermore, replacing activation-RMS scoring with pure weight magnitude yields no statistically clear accuracy difference. These findings characterize the behavior and failure modes of hard-threshold validation-guided pruning control.
\end{abstract}


\section{Introduction}
Deep neural networks frequently contain substantial parameter redundancy, prompting pruning methods that remove weights while preserving predictive accuracy. In unstructured pruning, individual scalar entries in weight tensors are masked to zero~\cite{lecun1989optimal,han2015learning} rather than removing whole channels or filters. Although binary masking preserves dense tensor shapes and does not yield wall-clock speedups on conventional dense hardware without specialized sparse kernels, it provides a controlled testbed for studying parameter saliency and sparsity-allocation schedules.

An iterative pruning algorithm faces two coupled design choices: (1) how to score weight importance, and (2) how to schedule the pruning fraction over iterations. Classical magnitude pruning scores weights by $|W_{ij}|$~\cite{han2015learning,han2016deep}, whereas activation-aware criteria such as Wanda~\cite{sun2024simple} scale magnitude by incoming activation norms. Independently, fixed-fraction or predefined polynomial schedules~\cite{zhu2018to} apply a predetermined sparsity curve without reacting to the model's validation trajectory.

This study evaluates whether coupling a Wanda-like layer-wise activation-RMS importance score with a validation-cross-entropy multiplicative controller offers practical advantages over magnitude-only, one-shot, fixed-fraction, and polynomial-schedule alternatives. Crucially, to separate the effect of sparse topology from the effect of extra gradient updates, we evaluate an unpruned control (\textit{Dense-extra}) that receives the exact fine-tuning epoch budget consumed by the adaptive controller, and we track all optimization epochs including rejected pruning attempts.

\section{Related Work}
Foundational unstructured pruning estimates parameter saliency from second-order loss curvature using diagonal or inverse Hessian approximations, as in Optimal Brain Damage~\cite{lecun1989optimal} and Optimal Brain Surgeon~\cite{hassibi1992second}. To avoid second-order derivative overhead in deep networks, magnitude-based pruning~\cite{han2015learning,han2016deep} removes weights with small $|W_{ij}|$ and alternates pruning with iterative retraining to recover accuracy. Extending this paradigm, the Lottery Ticket Hypothesis~\cite{frankle2019lottery} demonstrates that dense randomly initialized networks contain sparse trainable subnetworks that achieve competitive accuracy when retrained from early weights.

A complementary line of research governs how sparsity accumulates during training. Predefined gradual schedules---such as the cubic polynomial curve of Zhu and Gupta~\cite{zhu2018to}---increase sparsity monotonically along a fixed open-loop trajectory, and large-scale evaluations~\cite{gale2019state} confirm that tuned gradual magnitude pruning matches more complex heuristics across vision and language architectures. More recently, Wanda~\cite{sun2024simple} scores each weight by multiplying its magnitude with the $\ell_2$ norm of incoming activations per output row, achieving strong one-shot compression on large language models without retraining. In contrast to open-loop schedules and zero-shot LLM pruning, this study embeds a layer-wise activation-RMS variant inside a closed-loop validation-loss multiplicative controller that adjusts pruning steps dynamically via accept/rollback decisions on vision CNNs. Because our experiments isolate post-dense fine-tuning effects under a unified budget, the Wanda-style and polynomial-schedule baselines tested here are discrete fine-tuning adaptations rather than full pipeline reproductions.

\section{Proposed Method}

\subsection{Masked Parameterization}
For each prunable layer $m$ (restricted to \texttt{nn.Conv2d} and \texttt{nn.Linear} modules), let $W^{(m)}$ denote the weight tensor and $M^{(m)} \in \{0,1\}^{\text{shape}(W^{(m)})}$ a binary mask buffer initialized to ones. Effective weights are
\begin{equation}
\widetilde{W}^{(m)} = W^{(m)} \odot M^{(m)},
\end{equation}
where $\odot$ is element-wise multiplication. Biases and batch-normalization parameters are neither masked nor counted. Let $N_0 = \sum_m |W^{(m)}|$ be the total number of prunable weights and $N_{\text{active}} = \sum_m \sum_{i} M_i^{(m)}$ the active count. Retained fraction is $r = N_{\text{active}} / N_0$ and sparsity is $s = 1 - r$. During every fine-tuning step, gradients at masked coordinates are zeroed ($G^{(m)} \leftarrow G^{(m)} \odot M^{(m)}$) prior to the Adam update, and weights are re-masked ($W^{(m)} \leftarrow W^{(m)} \odot M^{(m)}$) immediately afterward.

\subsection{Activation-RMS Importance Scoring}
Prior to pruning in round $t$, forward pre-hooks record incoming activations $X$ on each prunable layer while the network is placed in evaluation mode (\texttt{model.eval()}) so batch-normalization layers use running statistics. Up to $K = 8$ mini-batches are drawn from the shuffled, augmented training loader ($8 \times 128 = 1024$ samples on CIFAR-10/100). For a convolutional input $X^{(b)} \in \mathbb{R}^{B \times C_{\text{in}} \times H \times W}$ in mini-batch $b$, the per-channel mean-square statistic is
\begin{equation}
q_j^{(b)} = \frac{1}{BHW} \sum_{n=1}^{B} \sum_{h=1}^{H} \sum_{w=1}^{W} \bigl(X_{n,j,h,w}^{(b)}\bigr)^2,
\end{equation}
and for a linear layer input $X^{(b)} \in \mathbb{R}^{B \times F}$,
\begin{equation}
q_j^{(b)} = \frac{1}{B} \sum_{n=1}^{B} \bigl(X_{n,j}^{(b)}\bigr)^2.
\end{equation}
Per-batch statistics are averaged equally across the $K$ mini-batches to form the empirical input RMS vector:
\begin{equation}
a_j = \sqrt{\frac{1}{K} \sum_{b=1}^{K} q_j^{(b)}}.
\end{equation}
For each weight indexed by output channel/unit $i$, input channel/feature $j$, and (for convolutions) spatial kernel indices $(u,v)$, the importance score is
\begin{equation}
I_{i,j,u,v} = |W_{i,j,u,v}| \, a_j \;\; \text{(Conv2d)}, \quad I_{i,j} = |W_{i,j}| \, a_j \;\; \text{(Linear)}.
\end{equation}
The magnitude-only ablation (\textit{Adaptive-Mag}) replaces this with $I^{\text{mag}} = |W|$. Because mini-batches from the training loader are randomly shuffled and augmented via random cropping and horizontal flipping, $a_j$ introduces stochasticity into the importance ranking at each round.

\subsection{Layer-Wise Masking and Connectivity Safeguard}
At attempt $t$ with current pruning fraction $f_t$, each prunable layer $m$ is processed independently. Let $n_m$ denote the number of currently active weights ($M^{(m)} = 1$) in layer $m$. The proposed number of removals is
\begin{equation}
k_m = \lfloor f_t \, n_m \rfloor.
\end{equation}
If $k_m > 0$, the $k_m$ active weights with the smallest importance scores are masked to zero (previously pruned weights are excluded by setting their masked scores to $+\infty$).

To prevent completely severed output units or filters, a local connectivity safeguard inspects every output slice $o$ along the first tensor dimension: if all incoming weights for slice $o$ are masked ($\sum M_o^{(m)} = 0$), the single weight with the maximum score $\arg\max I_o^{(m)}$ in that slice is restored to $1$ before weights are multiplied by the mask. This guarantees at least one non-zero incoming connection per output unit/channel (provided at least one non-zero score existed prior to the step), though it does not enforce global end-to-end path reachability across layers.

\subsection{Validation-Guided Multiplicative Controller}
Let $L_{\text{ref}}$ be the validation cross-entropy of the selected dense reference model. Starting from $f_1 = f_0 = 0.20$ with bounds $f_{\min} = 0.01$, $f_{\max} = 0.50$, and attempt budget $T_{\max} = 60$, each round $t$ executes Algorithm~\ref{alg:adaptive}. If pruning leaves $N_{\text{active}}$ unchanged, the procedure terminates immediately before fine-tuning. Otherwise, the candidate undergoes a block of $E_{\text{ft}} = 4$ Adam~\cite{kingma2015adam} fine-tuning epochs ($\text{lr} = 10^{-4}$), retaining the checkpoint within that 4-epoch block that achieves the lowest validation cross-entropy $L_{\text{val}}$. Note that the best-loss tracker is initialized to $+\infty$ and the Adam optimizer is re-instantiated at the start of every block (resetting first and second moment estimates), so at least one gradient update is always applied and accepted into the block's best checkpoint.

A candidate is accepted if
\begin{equation}
L_{\text{val}}(M_t) \le L_{\text{ref}} + \delta, \qquad \delta = 0.005.
\end{equation}
The test partition is never accessed by the controller. Upon acceptance, $f_{t+1} = \min(f_{\max}, \alpha f_t)$ with $\alpha = 1.3$; upon rejection, parameters and masks are restored to their pre-attempt state and $f_{t+1} = \beta f_t$ with $\beta = 0.5$. The loop halts when $f_{t+1} < f_{\min}$, when $t = T_{\max}$, or when a step selects zero additional weights. Consequently, total fine-tuning epochs reported for the adaptive methods include the $4$-epoch blocks consumed by rejected attempts.

\begin{algorithm}[t]
\caption{Validation-Guided Adaptive Pruning}
\label{alg:adaptive}
\begin{algorithmic}[1]
\Require Dense reference $(W_{\text{ref}}, M_{\text{ref}})$, loss $L_{\text{ref}}$, $f_0=0.20$, $\alpha=1.3$, $\beta=0.5$, $f_{\min}=0.01$, $f_{\max}=0.50$, $\delta=0.005$, $T_{\max}=60$.
\State $f \leftarrow f_0$, $(W, M) \leftarrow (W_{\text{ref}}, M_{\text{ref}})$
\For{$t = 1, \dots, T_{\max}$}
    \State Save $(W_{\text{prev}}, M_{\text{prev}}) \leftarrow (W, M)$, $N_{\text{prev}} \leftarrow \text{active}(M)$
    \State Estimate $a_j$ via $K=8$ training batches; prune $\lfloor f \cdot n_m \rfloor$ weights per layer + safeguard
    \If{$\text{active}(M) = N_{\text{prev}}$} \textbf{break} \EndIf
    \State Fine-tune 4 epochs (Adam, $\text{lr}=10^{-4}$); select min-$L_{\text{val}}$ checkpoint in block
    \If{$L_{\text{val}} \le L_{\text{ref}} + \delta$}
        \State $f \leftarrow \min(f_{\max}, \alpha f)$
    \Else
        \State Restore $(W, M) \leftarrow (W_{\text{prev}}, M_{\text{prev}})$
        \State $f \leftarrow \beta f$
    \EndIf
    \If{$f < f_{\min}$} \textbf{break} \EndIf
\EndFor
\end{algorithmic}
\end{algorithm}

\section{Experimental Setup}

\subsection{Datasets and Partitioning}
Experiments are conducted on CIFAR-10 and CIFAR-100~\cite{krizhevsky2009learning} ($50{,}000$ training and $10{,}000$ test images of size $32 \times 32 \times 3$). Using a fixed random permutation (\texttt{np.random.default\_rng(0)}), the $50{,}000$ training images are split once into $45{,}000$ training and $5{,}000$ validation images; the official $10{,}000$-image test set is held out exclusively for final reporting. Images are stored in GPU memory as \texttt{uint8} tensors, scaled to $[0,1]$, augmented during training via GPU-batched random $32 \times 32$ cropping with $4$-pixel zero padding and random horizontal flips ($p=0.5$), and standardized with dataset channel means/stds: $(0.4914, 0.4822, 0.4465)$ / $(0.2470, 0.2435, 0.2616)$ for CIFAR-10, and $(0.5071, 0.4867, 0.4408)$ / $(0.2675, 0.2565, 0.2761)$ for CIFAR-100. Training batch size is $128$; validation and test batch size is $512$.

\subsection{Architectures and Dense Reference Training}
\begin{itemize}
\item \textbf{SmallCNN:} Three $3 \times 3$ convolutional layers with padding $1$ and ReLU activations ($3 \to 32$, $32 \to 64$, $64 \to 128$), with $2 \times 2$ max pooling after the first two convolutions, adaptive average pooling to $1 \times 1$, flattening, and a linear classifier ($128 \to 10$ or $100$). Total prunable weights: $N_0 = 94{,}304$ (CIFAR-10) and $105{,}824$ (CIFAR-100).
\item \textbf{CIFAR-adapted ResNet-18:} Standard \texttt{torchvision.models.resnet18}~\cite{he2016deep} modified by replacing the $7 \times 7$ stride-2 initial convolution with a $3 \times 3$ stride-1, padding-1 convolution without bias, and replacing the initial max-pooling layer with an identity mapping. Total prunable weights: $N_0 = 11{,}164{,}352$.
\end{itemize}
For each seed $s \in \{0,1,2,3,4\}$, the dense network is trained for $60$ epochs with Adam~\cite{kingma2015adam} ($\text{lr}=10^{-3}$) and cosine annealing~\cite{loshchilov2017sgdr} ($T_{\max}=60$), keeping the lowest-validation-loss checkpoint. A copy is then polished for $10$ epochs with Adam ($\text{lr}=10^{-4}$), and whichever of the pre-polish or post-polish checkpoints has lower validation cross-entropy becomes the dense reference.

\subsection{Baseline Protocols and Implementation Details}
To ensure paired comparability within each seed $s$, every method starts from the same dense reference checkpoint and resets PyTorch and NumPy RNGs to $10{,}000 + s$. Unless noted, baselines match the realized active-weight count $N_{\text{target}}$ of \textit{Adaptive-RMS} for that seed:
\begin{itemize}
\item \textbf{Dense-extra:} Unpruned reference fine-tuned for $E_{\text{ctrl}} = \max(1, E_{\text{adaptive}})$ epochs in a single Adam ($\text{lr}=10^{-4}$) run.
\item \textbf{Adaptive-Mag:} Identical controller using $|W|$ instead of $|W|\,a_j$ (trajectory-coupled; does not match $N_{\text{target}}$).
\item \textbf{One-shot Mag:} Layer-wise magnitude pruning to $N_{\text{target}}$, followed by $30$ fine-tuning epochs.
\item \textbf{Wanda-style (no FT / FT):} One-shot activation-RMS pruning ranked per output slice (\texttt{group="output"}), evaluated with $0$ or $30$ fine-tuning epochs. Because per-output floor rounding $\lfloor f n_{m,o}\rfloor$ rounds down on every output channel/unit independently, this baseline retains slightly more weights than $N_{\text{target}}$ (averaging $+126.0$ weights on CIFAR-10/SmallCNN, $+164.6$ on CIFAR-100/SmallCNN, and $+1{,}823.2$ on CIFAR-10/ResNet-18, e.g., $+2{,}656$ on ResNet-18 seed~3 and $+1{,}454$ on seed~4).
\item \textbf{GMP Mag (10 steps):} Layer-wise Zhu--Gupta cubic schedule~\cite{zhu2018to}, $s_t = s_f [1 - (1 - t/T)^3]$ over $T=10$ steps with $4$ fine-tuning epochs per step ($40$ epochs total), where $s_f = 1 - N_{\text{target}}/N_0$.
\item \textbf{GMP Mag / RMS ($\ge 10$ steps):} Same layer-wise cubic schedule with $T = \max(10, R_{\text{adaptive}})$, where $R_{\text{adaptive}}$ is the total attempted rounds (accepted + rejected) of Adaptive-RMS, matching Adaptive-RMS's epoch budget on SmallCNN. Note that when $N_{\text{target}} = N_0$ (ResNet-18 seed~0), $f=0$ skips pruning yet still executes all $T$ 4-epoch optimizer-reset blocks.
\item \textbf{Fixed-fraction RMS:} Repeated $20\%$ layer-wise RMS pruning ($4$ epochs/step, capped at $100$ iterations) with step fraction $\min(0.20, 1 - N_{\text{target}}/N_{\text{cur}})$ until reaching $N_{\text{target}}$.
\end{itemize}

\subsection{Metrics, Statistical Reporting, and Reproducibility Note}
\label{sec:setup_metrics}
We report mean $\pm$ sample standard deviation (ddof $= 1$) over $n=5$ seeds for retained prunable weights (\%), test accuracy (\%), validation cross-entropy (CE), and mean post-dense fine-tuning epochs. Paired differences $\bar{d}$ (Adaptive-RMS minus comparator, in percentage points) use $95\%$ Student-$t$ intervals $\bar{d} \pm t_{0.025,4} s_d / \sqrt{5}$ ($t_{0.025,4} = 2.7764$). Confidence intervals are descriptive; an interval spanning zero does not prove equivalence.

Experiments were run in Google Colab Tesla~T4 GPU sessions (notebook outputs record PyTorch \texttt{2.14.1+cu130}, Torchvision \texttt{0.29.1+cu130}, CUDA \texttt{13.0}, Python \texttt{3.13.16}; post-run summary tables were exported later in a Python \texttt{3.13.18} / PyTorch \texttt{2.14.1+cpu} session). Preserved notebook outputs record per-seed execution times of $227.7$~min for CIFAR-10/ResNet-18 seed~3 and $324.3$~min for recovered seed~4; earlier SmallCNN and ResNet-18 seeds~0--2 timings were truncated when Colab clipped the primary execution log to its last $5{,}000$ lines.

\textbf{Reproducibility note:} CUDA kernels were not run in deterministic mode across separate Colab GPU sessions. Additionally, ResNet-18 seed~4 was interrupted during the initial run and resumed from its cached dense checkpoint in a subsequent Tesla~T4 session. Consequently, seed~4's recovered trajectory ($18.44\%$ retained, $2{,}059{,}080$ weights, $90.88\%$ accuracy) differed from the interrupted partial log ($16.44\%$ retained, $1{,}835{,}716$ weights, $90.93\%$ accuracy), and the five-seed mean dense validation CE in summary exports ($0.271239$) differs by $+1.9 \times 10^{-6}$ from the mean of the five cached checkpoint references ($0.271237$).

\section{Results and Discussion}

\subsection{Per-Benchmark Accuracy, Sparsity, and Baseline Comparisons}
We evaluate all eleven configurations across three benchmarks spanning two datasets and two model capacities, comparing retained prunable weights, test accuracy, validation cross-entropy, and post-dense optimization epochs. Paired statistical confidence intervals are analyzed subsequently in Section~\ref{sec:paired}.

\begin{figure}[htbp]
\centering
\includegraphics[width=\columnwidth]{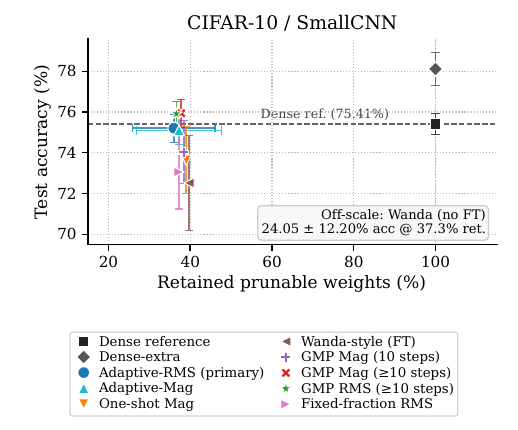}
\caption{Mean test accuracy versus retained prunable weights on CIFAR-10 / SmallCNN across five random seeds (Table~\ref{tab:c10_smallcnn}). Error bars show $\pm 1$ sample SD; horizontal SD bars are shown for the trajectory-coupled adaptive methods. Six matched-sparsity methods apply small display-only horizontal offsets ($-1.2\%$ to $+2.4\%$) so overlapping markers remain distinct. \textit{Wanda-style (no FT)} falls below the plotted range and is annotated numerically.}
\label{fig:c10_smallcnn}
\end{figure}

\textbf{CIFAR-10 / SmallCNN:} First, we examine the lower-capacity CIFAR-10 / SmallCNN benchmark ($N_0 = 94{,}304$) to assess how aggressively validation-guided pruning compresses a compact three-layer convolutional network relative to fixed and polynomial baselines. Figure~\ref{fig:c10_smallcnn} visualizes the accuracy--retention trade-off across all methods, and Table~\ref{tab:c10_smallcnn} reports the exact five-seed statistics.

\begin{table}[htbp]
\centering
\caption{CIFAR-10 with SmallCNN ($N_0 = 94{,}304$, $n=5$ seeds, mean $\pm$ sample SD). Ret.: retained weights (\%); Acc.: test accuracy (\%); Val CE: validation cross-entropy; Ep.: post-dense epochs (excluding the 60+10 dense phase).}
\label{tab:c10_smallcnn}
\footnotesize
\setlength{\tabcolsep}{1.8pt}
\begin{tabular}{lcccc}
\toprule
Method & Ret.\ (\%) & Acc.\ (\%) & Val CE & Ep. \\
\midrule
Dense reference          & $100.00 \pm 0.00$ & $75.41 \pm 0.53$  & $0.714 \pm 0.018$ & --- \\
Dense-extra              & $100.00 \pm 0.00$ & $78.11 \pm 0.81$  & $0.640 \pm 0.020$ & $132.0$ \\
\midrule
Adaptive-RMS (primary)   & $37.21 \pm 10.09$ & $75.21 \pm 0.68$  & $0.716 \pm 0.017$ & $132.0$ \\
Adaptive-Mag             & $37.27 \pm 10.44$ & $75.10 \pm 0.69$  & $0.716 \pm 0.017$ & $126.4$ \\
One-shot Mag             & $37.23 \pm 10.08$ & $73.64 \pm 1.63$  & $0.758 \pm 0.048$ & $30.0$ \\
Wanda-style, no FT       & $37.34 \pm 10.09$ & $24.05 \pm 12.20$ & $2.893 \pm 0.837$ & $0.0$ \\
Wanda-style, FT          & $37.34 \pm 10.09$ & $72.52 \pm 2.31$  & $0.787 \pm 0.062$ & $30.0$ \\
GMP Mag, 10 steps        & $37.23 \pm 10.08$ & $74.02 \pm 1.54$  & $0.744 \pm 0.047$ & $40.0$ \\
GMP Mag, $\ge 10$ steps  & $37.23 \pm 10.08$ & $75.94 \pm 0.68$  & $0.690 \pm 0.018$ & $132.0$ \\
GMP RMS, $\ge 10$ steps  & $37.21 \pm 10.09$ & $75.91 \pm 0.59$  & $0.695 \pm 0.013$ & $132.0$ \\
Fixed-fraction RMS       & $37.21 \pm 10.09$ & $73.06 \pm 1.81$  & $0.776 \pm 0.051$ & $24.8$ \\
\bottomrule
\end{tabular}
\end{table}

As shown in Fig.~\ref{fig:c10_smallcnn} and Table~\ref{tab:c10_smallcnn}, \textit{Adaptive-RMS} prunes nearly two-thirds of weights ($37.21\%$ retained) while remaining within $0.20$ percentage points of the dense reference ($75.21\%$ vs.\ $75.41\%$). However, at the exact same $132.0$-epoch post-dense budget and matched sparsity, both cubic polynomial schedules achieve higher accuracy and lower validation CE (\textit{GMP Mag $\ge 10$}: $75.94\%$, $0.690$; \textit{GMP RMS $\ge 10$}: $75.91\%$, $0.695$). Meanwhile, \textit{Dense-extra} reaches the highest accuracy overall ($78.11\%$), whereas shorter-budget pruning baselines (\textit{One-shot Mag}, \textit{Wanda-style FT}, \textit{Fixed-fraction RMS}) attain $72.52\%$--$73.64\%$ under $24.8$--$30.0$ fine-tuning epochs.

\begin{figure}[htbp]
\centering
\includegraphics[width=\columnwidth]{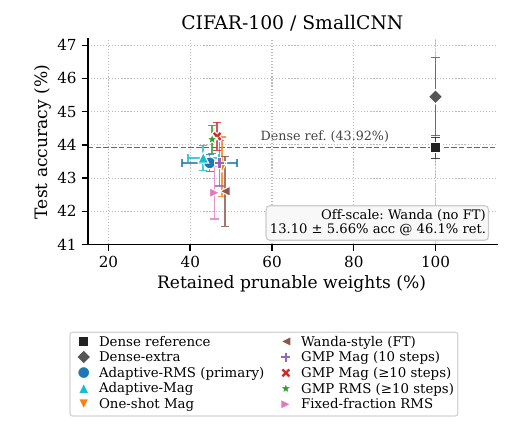}
\caption{Mean test accuracy versus retained prunable weights on CIFAR-100 / SmallCNN across five random seeds (Table~\ref{tab:c100_smallcnn}). Error bars and display-only horizontal offsets follow Fig.~\ref{fig:c10_smallcnn}; \textit{Wanda-style (no FT)} falls below the plotted range and is annotated numerically.}
\label{fig:c100_smallcnn}
\end{figure}

\textbf{CIFAR-100 / SmallCNN:} Next, we evaluate the same SmallCNN architecture ($N_0 = 105{,}824$) on CIFAR-100 to test how the fixed $\delta = 0.005$ validation margin behaves on a more fine-grained, 100-class classification task. Figure~\ref{fig:c100_smallcnn} and Table~\ref{tab:c100_smallcnn} summarize the resulting accuracy--compression trade-offs.

\begin{table}[htbp]
\centering
\caption{CIFAR-100 with SmallCNN ($N_0 = 105{,}824$, $n=5$ seeds, mean $\pm$ sample SD). Column abbreviations follow Table~\ref{tab:c10_smallcnn}.}
\label{tab:c100_smallcnn}
\footnotesize
\setlength{\tabcolsep}{1.8pt}
\begin{tabular}{lcccc}
\toprule
Method & Ret.\ (\%) & Acc.\ (\%) & Val CE & Ep. \\
\midrule
Dense reference          & $100.00 \pm 0.00$ & $43.92 \pm 0.32$ & $2.290 \pm 0.017$ & --- \\
Dense-extra              & $100.00 \pm 0.00$ & $45.45 \pm 1.17$ & $2.220 \pm 0.048$ & $76.0$ \\
\midrule
Adaptive-RMS (primary)   & $45.97 \pm 6.72$  & $43.46 \pm 0.25$ & $2.291 \pm 0.020$ & $76.0$ \\
Adaptive-Mag             & $43.21 \pm 3.69$  & $43.61 \pm 0.38$ & $2.289 \pm 0.019$ & $100.0$ \\
One-shot Mag             & $45.98 \pm 6.71$  & $43.34 \pm 0.90$ & $2.312 \pm 0.027$ & $30.0$ \\
Wanda-style, no FT       & $46.13 \pm 6.71$  & $13.10 \pm 5.66$ & $4.926 \pm 0.907$ & $0.0$ \\
Wanda-style, FT          & $46.13 \pm 6.71$  & $42.60 \pm 1.05$ & $2.321 \pm 0.036$ & $30.0$ \\
GMP Mag, 10 steps        & $45.98 \pm 6.71$  & $43.45 \pm 0.69$ & $2.299 \pm 0.016$ & $40.0$ \\
GMP Mag, $\ge 10$ steps  & $45.98 \pm 6.72$  & $44.26 \pm 0.42$ & $2.270 \pm 0.028$ & $76.0$ \\
GMP RMS, $\ge 10$ steps  & $45.97 \pm 6.72$  & $44.16 \pm 0.42$ & $2.270 \pm 0.026$ & $76.0$ \\
Fixed-fraction RMS       & $45.97 \pm 6.72$  & $42.56 \pm 0.79$ & $2.324 \pm 0.026$ & $19.2$ \\
\bottomrule
\end{tabular}
\end{table}

On CIFAR-100 / SmallCNN (Fig.~\ref{fig:c100_smallcnn}, Table~\ref{tab:c100_smallcnn}), \textit{Adaptive-RMS} terminates earlier and retains more parameters ($45.97\%$) to satisfy the validation CE bound ($2.291$ vs.\ $2.290$ dense), yielding $43.46\%$ accuracy versus $43.92\%$ dense. Consistent with CIFAR-10, both matched-budget cubic schedules (\textit{GMP Mag $\ge 10$}: $44.26\%$; \textit{GMP RMS $\ge 10$}: $44.16\%$ at $76.0$ epochs) surpass both the dense reference and the adaptive controller, while \textit{Dense-extra} again leads all models at $45.45\%$.

\begin{figure}[htbp]
\centering
\includegraphics[width=\columnwidth]{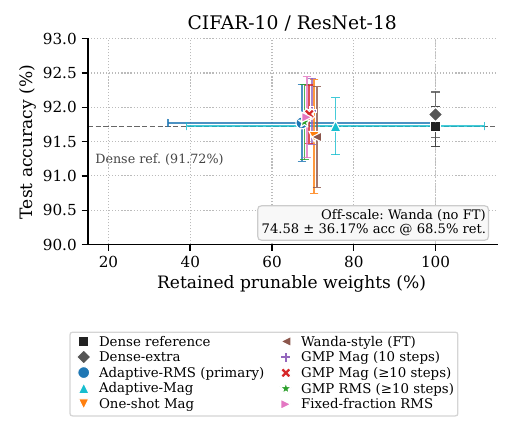}
\caption{Mean test accuracy versus retained prunable weights on CIFAR-10 / CIFAR-adapted ResNet-18 across five random seeds (Table~\ref{tab:c10_resnet18}). Error bars and display-only horizontal offsets follow Fig.~\ref{fig:c10_smallcnn}; \textit{Wanda-style (no FT)} falls below the plotted range and is annotated numerically. Symmetric $\pm 1$ sample SD horizontal bars for adaptive methods extend beyond $100\%$ due to severe cross-seed skew ($18.44\%$--$100.00\%$).}
\label{fig:c10_resnet18}
\end{figure}

\textbf{CIFAR-10 / ResNet-18:} Finally, we scale to the CIFAR-adapted ResNet-18 architecture ($N_0 = 11{,}164{,}352$) to examine whether validation-guided adaptive control behaves consistently on a well-converged, over-parameterized residual network. Figure~\ref{fig:c10_resnet18} and Table~\ref{tab:c10_resnet18} present the benchmark results.

\begin{table}[htbp]
\centering
\caption{CIFAR-10 with CIFAR-adapted ResNet-18 ($N_0 = 11{,}164{,}352$, $n=5$ seeds, mean $\pm$ sample SD). Column abbreviations follow Table~\ref{tab:c10_smallcnn}.}
\label{tab:c10_resnet18}
\footnotesize
\setlength{\tabcolsep}{1.8pt}
\begin{tabular}{lcccc}
\toprule
Method & Ret.\ (\%) & Acc.\ (\%) & Val CE & Ep. \\
\midrule
Dense reference          & $100.00 \pm 0.00$ & $91.72 \pm 0.29$  & $0.271 \pm 0.007$ & --- \\
Dense-extra              & $100.00 \pm 0.00$ & $91.89 \pm 0.33$  & $0.279 \pm 0.011$ & $31.2$ \\
\midrule
Adaptive-RMS (primary)   & $68.53 \pm 32.78$ & $91.77 \pm 0.56$  & $0.274 \pm 0.008$ & $31.2$ \\
Adaptive-Mag             & $75.56 \pm 36.42$ & $91.72 \pm 0.42$  & $0.271 \pm 0.008$ & $29.6$ \\
One-shot Mag             & $68.53 \pm 32.78$ & $91.57 \pm 0.83$  & $0.277 \pm 0.012$ & $30.0$ \\
Wanda-style, no FT       & $68.54 \pm 32.77$ & $74.58 \pm 36.17$ & $0.894 \pm 1.336$ & $0.0$ \\
Wanda-style, FT          & $68.54 \pm 32.77$ & $91.57 \pm 0.73$  & $0.277 \pm 0.012$ & $30.0$ \\
GMP Mag, 10 steps        & $68.53 \pm 32.78$ & $91.94 \pm 0.48$  & $0.335 \pm 0.037$ & $40.0$ \\
GMP Mag, $\ge 10$ steps  & $68.53 \pm 32.78$ & $91.90 \pm 0.42$  & $0.332 \pm 0.036$ & $42.4$ \\
GMP RMS, $\ge 10$ steps  & $68.53 \pm 32.78$ & $91.78 \pm 0.55$  & $0.329 \pm 0.031$ & $42.4$ \\
Fixed-fraction RMS       & $68.53 \pm 32.78$ & $91.85 \pm 0.59$  & $0.282 \pm 0.015$ & $16.0$ \\
\bottomrule
\end{tabular}
\end{table}

Figure~\ref{fig:c10_resnet18} and Table~\ref{tab:c10_resnet18} reveal a markedly different regime on ResNet-18. All ten fine-tuned or unpruned configurations cluster tightly between $91.57\%$ and $91.94\%$ test accuracy, within $0.25$ points of the $91.72\%$ dense reference. Unlike SmallCNN, however, realized weight retention exhibits massive cross-seed dispersion ($\pm 32.78\%$ to $\pm 36.42\%$ SD around means of $68.53\%$ and $75.56\%$), pointing to seed-dependent controller stalling that we dissect in Section~\ref{sec:instability}.

\subsection{Paired Statistical Comparisons and Schedule Effects}
\label{sec:paired}
Because every comparator starts from the same dense checkpoint and (for sparsity-matched baselines) prunes to the same realized parameter budget within each seed, paired seed-by-seed differences eliminate initialization variance that otherwise widens marginal SD bars. To quantify these within-seed contrasts cleanly, Table~\ref{tab:paired} reports the five-seed mean paired test-accuracy differences ($\bar{d}$, \textit{Adaptive-RMS} minus comparator) together with $95\%$ Student-$t$ intervals across all three benchmarks.

\begin{table}[htbp]
\centering
\caption{Selected paired test-accuracy differences (Adaptive-RMS minus comparator, percentage points) with unadjusted descriptive $95\%$ Student-$t$ intervals ($n=5$).}
\label{tab:paired}
\footnotesize
\setlength{\tabcolsep}{3.5pt}
\begin{tabular}{llcc}
\toprule
Benchmark & Comparator & $\bar{d}$ & $95\%$ CI \\
\midrule
CIFAR-10 /   & Dense                & $-0.20$ & $[-0.75, +0.35]$ \\
SmallCNN     & Dense-extra          & $-2.90$ & $[-4.10, -1.70]$ \\
             & Adaptive-Mag         & $+0.11$ & $[-0.31, +0.52]$ \\
             & GMP Mag ($\ge 10$)   & $-0.73$ & $[-1.17, -0.30]$ \\
             & GMP RMS ($\ge 10$)   & $-0.70$ & $[-0.98, -0.43]$ \\
\midrule
CIFAR-100 /  & Dense                & $-0.46$ & $[-0.93, +0.01]$ \\
SmallCNN     & Dense-extra          & $-1.99$ & $[-3.40, -0.58]$ \\
             & Adaptive-Mag         & $-0.15$ & $[-0.59, +0.28]$ \\
             & GMP Mag ($\ge 10$)   & $-0.80$ & $[-1.16, -0.44]$ \\
             & GMP RMS ($\ge 10$)   & $-0.71$ & $[-1.22, -0.19]$ \\
\midrule
CIFAR-10 /   & Dense                & $+0.05$ & $[-0.36, +0.46]$ \\
ResNet-18    & Dense-extra          & $-0.12$ & $[-0.60, +0.36]$ \\
             & Adaptive-Mag         & $+0.05$ & $[-0.18, +0.27]$ \\
             & GMP Mag ($\ge 10$)   & $-0.13$ & $[-0.44, +0.19]$ \\
             & GMP RMS ($\ge 10$)   & $-0.01$ & $[-0.19, +0.16]$ \\
\bottomrule
\end{tabular}
\end{table}

Table~\ref{tab:paired} establishes that on both SmallCNN benchmarks, matched-budget cubic polynomial schedules consistently outperform \textit{Adaptive-RMS} at identical sparsity and identical fine-tuning epochs: on CIFAR-10/SmallCNN, \textit{Adaptive-RMS} trails \textit{GMP Mag $\ge 10$} by $-0.73$ points ($[-1.17, -0.30]$) and \textit{GMP RMS $\ge 10$} by $-0.70$ points ($[-0.98, -0.43]$); on CIFAR-100/SmallCNN, the deficits are $-0.80$ ($[-1.16, -0.44]$) and $-0.71$ ($[-1.22, -0.19]$). Smooth monotonic sparsity scheduling thus uses the optimization budget more effectively than trial-and-error accept/reject steps. Conversely, while \textit{Adaptive-RMS} outperforms \textit{Fixed-fraction RMS} ($+2.15$ points, $[+0.46, +3.85]$) and \textit{One-shot Mag} ($+1.57$ points, $[+0.08, +3.06]$) on CIFAR-10/SmallCNN (paired notebook contrasts under the Table~\ref{tab:c10_smallcnn} protocol), those two baselines received less than one-quarter of the adaptive controller's $132.0$ fine-tuning epochs ($24.8$ and $30.0$).

On CIFAR-10/ResNet-18, every paired accuracy CI in Table~\ref{tab:paired} spans zero, showing no statistically clear accuracy difference across fine-tuned baselines. Notably, however, Table~\ref{tab:c10_resnet18} exposes elevated validation CE for GMP variants ($0.329$--$0.335$ vs.\ $0.274$ for \textit{Adaptive-RMS}), visible directly in the preserved seed~3 log ($0.356$--$0.365$ vs.\ $0.285$ for \textit{Adaptive-RMS}) and persisting structurally even on seed~0, where $100.00\%$ retention ($0.262$ dense CE) sets $f=0$ yet still executes all $T=10$ blocks. This stems directly from the \texttt{train\_keep\_best} helper initializing $\text{best} = \infty$ and recreating Adam at every 4-epoch step: forcing $10$ or more optimizer-reset blocks causes the well-converged ResNet-18 checkpoint to drift upward in validation CE despite slightly higher mean test accuracy ($91.78\%$--$91.94\%$, specifically $91.90\%$--$91.94\%$ for magnitude GMP variants).

\subsection{Disentangling Sparsity from Additional Optimization (Dense-extra)}
Comparing against \textit{Dense-extra} isolates the effect of continued low-learning-rate fine-tuning from structural weight removal. In Table~\ref{tab:paired}, \textit{Adaptive-RMS} trails \textit{Dense-extra} by $-2.90$ percentage points ($[-4.10, -1.70]$) on CIFAR-10/SmallCNN and $-1.99$ points ($[-3.40, -0.58]$) on CIFAR-100/SmallCNN, while \textit{Dense-extra} also gains $+2.70$ and $+1.53$ percentage points over the corresponding $60+10$ dense references (Tables~\ref{tab:c10_smallcnn}--\ref{tab:c100_smallcnn}). This confirms that the SmallCNN dense baselines were under-optimized relative to extended $\text{lr}=10^{-4}$ Adam training, so apparent accuracy preservation during iterative SmallCNN pruning reflects continued gradient optimization alongside sparse mask adaptation. By contrast, on already well-converged ResNet-18, \textit{Dense-extra} and \textit{Adaptive-RMS} show no clear paired difference ($-0.12$ points, $[-0.60, +0.36]$).

\subsection{Activation-RMS vs.\ Magnitude Ablation}
Paired comparisons in Table~\ref{tab:paired} show no statistically clear accuracy gain from activation-RMS scaling over pure scalar magnitude: \textit{Adaptive-RMS} minus \textit{Adaptive-Mag} is $+0.11$ ($[-0.31, +0.52]$) on CIFAR-10/SmallCNN, $-0.15$ ($[-0.59, +0.28]$) on CIFAR-100/SmallCNN, and $+0.05$ ($[-0.18, +0.27]$) on ResNet-18. Because feedback acceptance couples importance rankings to realized sparsity, the two controllers converge to slightly different retention levels on CIFAR-100/SmallCNN ($45.97\%$ vs.\ $43.21\%$) and ResNet-18 ($68.53\%$ vs.\ $75.56\%$, detailed in Section~\ref{sec:instability}). Crucially, when sparsity and epochs are matched identically between \textit{GMP RMS $\ge 10$} and \textit{GMP Mag $\ge 10$} (Tables~\ref{tab:c10_smallcnn}--\ref{tab:c10_resnet18}), mean accuracies remain indistinguishable ($75.91\%$ vs.\ $75.94\%$, $44.16\%$ vs.\ $44.26\%$, and $91.78\%$ vs.\ $91.90\%$).

\subsection{Controller Instability and Optimization Cost}
\label{sec:instability}
\begin{figure}[htbp]
\centering
\includegraphics[width=\columnwidth]{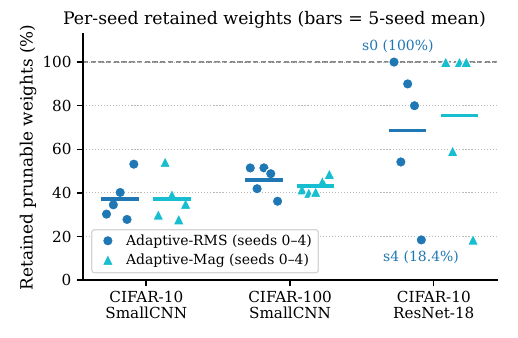}
\caption{Per-seed realized retained weights (seeds $0$--$4$) and five-seed means (horizontal bars) for \textit{Adaptive-RMS} and \textit{Adaptive-Mag} across all three benchmarks, contrasting consistent SmallCNN retention with extreme seed-level divergence ($18.44\%$--$100.00\%$, seeds $s_4$ and $s_0$) on ResNet-18.}
\label{fig:per_seed_retained}
\end{figure}

To diagnose why ResNet-18 retention varies by over $80$ percentage points across seeds (Table~\ref{tab:c10_resnet18}), we examine the realized retained-weight distribution for every individual seed ($0$--$4$) under both adaptive controllers. Figure~\ref{fig:per_seed_retained} displays these seed-level trajectories alongside their five-seed means.

Figure~\ref{fig:per_seed_retained} exposes the fragility of combining a rigid validation-loss ceiling ($\delta = 0.005$) with multiplicative step decay. While SmallCNN retention stays within moderate bands ($27.83\%$--$53.19\%$ on CIFAR-10; $36.18\%$--$51.49\%$ on CIFAR-100), CIFAR-10/ResNet-18 diverges sharply across seeds under \textit{Adaptive-RMS}:
\begin{itemize}
\item \textbf{Seed 0 ($100.00\%$ retained):} All five attempts ($f = 0.20, 0.10, 0.05, 0.025, 0.0125$) exceeded $L_{\text{ref}} + 0.005$ after 4-epoch Adam fine-tuning, halting at $f < 0.01$ after $20$ wasted epochs with zero weights removed.
\item \textbf{Seeds 2 and 3 ($90.00\%$ and $80.00\%$ retained):} A single accepted step ($f = 0.10$ in seed~2, $f = 0.20$ in seed~3) was followed by five consecutive rejections ($24$ epochs).
\item \textbf{Seed 1 ($54.20\%$ retained):} Three accepted steps ($f = 0.20, 0.26, 0.0845$) and six rejections consumed $36$ epochs.
\item \textbf{Seed 4 ($18.44\%$ retained):} Thirteen rounds ($52$ epochs) compressed the model to $2{,}059{,}080$ active weights ($90.88\%$ test accuracy).
\end{itemize}
Under \textit{Adaptive-Mag}, ResNet-18 stalled at $100.00\%$ retention on three of five seeds (0, 2, 3). This behavior arises because ResNet-18's dense reference sits in a sharp validation-loss basin ($0.262$--$0.281$); restarting Adam at $\text{lr} = 10^{-4}$ for only $4$ epochs frequently pushes short-term validation loss slightly past the hard $+0.005$ tolerance, triggering exponential halving ($\beta = 0.5$) and premature exit.

\begin{figure}[htbp]
\centering
\includegraphics[width=\columnwidth]{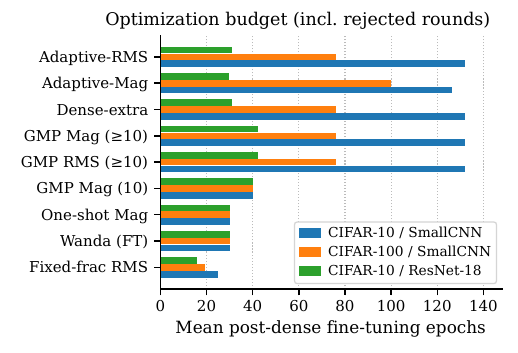}
\caption{Mean post-dense fine-tuning epochs across the nine post-dense fine-tuned methods and three benchmarks, including 4-epoch blocks consumed by rejected rollback attempts in the adaptive procedures (\textit{Dense} and \textit{Wanda-style no FT} have zero post-dense epochs and are omitted).}
\label{fig:optimization_budget}
\end{figure}

Beyond unstable compression, rollback attempts carry a substantial optimization cost because every rejected round still executes a full 4-epoch fine-tuning block before restoring weights. To compare realized computational budgets across methods, Figure~\ref{fig:optimization_budget} plots mean post-dense fine-tuning epochs for all nine fine-tuned procedures.

Figure~\ref{fig:optimization_budget} highlights this hidden overhead: \textit{Adaptive-RMS} spends $132.0$ post-dense epochs ($33.0$ total attempts) on CIFAR-10/SmallCNN and $76.0$ epochs on CIFAR-100/SmallCNN, exceeding the $24.8$ and $19.2$ epochs required by \textit{Fixed-fraction RMS} to reach identical sparsities by factors of $5.3\times$ and $4.0\times$, respectively.

\subsection{Necessity of Recovery Fine-Tuning in Vision Models}
Finally, Tables~\ref{tab:c10_smallcnn}--\ref{tab:c10_resnet18} show that zero-shot \textit{Wanda-style (no FT)} degrades severely across all three vision benchmarks: mean accuracy collapses to $24.05 \pm 12.20\%$ on CIFAR-10/SmallCNN and $13.10 \pm 5.66\%$ on CIFAR-100/SmallCNN. On ResNet-18, individual seeds 0--3 remain at $91.81\%$, $86.99\%$, $92.19\%$, and $91.91\%$ where sparsity is mild, whereas seed~4 ($81.54\%$ sparsity) collapses to random chance ($10.00\%$, validation CE $3.282$). Applying $30$ recovery epochs (\textit{Wanda-style FT}) restores mean accuracy to $72.52\%$, $42.60\%$, and $91.57\%$. Unlike large language models where one-shot Wanda preserves accuracy without retraining~\cite{sun2024simple}, these compact vision CNNs require post-pruning weight adaptation at high sparsities.

\section{Limitations}
Several factors bound the interpretation of this study:
\begin{enumerate}
\item \textbf{No runtime or memory speedup measurements:} Unstructured masks are applied to dense PyTorch tensors; active parameter counts do not translate directly to wall-clock latency, FLOPs, or memory savings on dense GPU hardware.
\item \textbf{Small sample size ($n = 5$):} Five seeds yield wide $95\%$ Student-$t$ intervals ($t_{0.025,4} = 2.7764$) and limit statistical power, particularly on ResNet-18 where sparsity variance is extreme.
\item \textbf{Fixed controller hyperparameters and protocol coupling:} Parameters ($\alpha = 1.3$, $\beta = 0.5$, $\delta = 0.005$, $f_0 = 0.20$, $E_{\text{ft}} = 4$) were fixed a priori without hyperparameter sweeps, and \texttt{train\_keep\_best} initializes $\text{best} = \infty$ while resetting Adam at every block, penalizing multi-step schedules on ResNet-18.
\item \textbf{Stochastic calibration and validation reuse:} Activation RMS is estimated from $8$ randomly shuffled, augmented training batches rather than a fixed calibration set, and repeated candidate evaluation on the $5{,}000$-image validation split introduces potential validation-set adaptation.
\item \textbf{Adapted baselines and environment non-determinism:} Baseline comparisons adapt Zhu--Gupta and Wanda ideas into discrete 4-epoch or 30-epoch Adam blocks rather than reproducing original training pipelines. Separate Colab GPU sessions without deterministic CUDA prevented bit-for-bit reproduction across sessions, as documented in the Section~\ref{sec:setup_metrics} reproducibility note.
\end{enumerate}

\section{Conclusion}
This empirical audit evaluated validation-guided multiplicative pruning control coupled with layer-wise activation-RMS scoring across SmallCNN and ResNet-18. Three principal findings emerge: (1) matched-budget cubic polynomial schedules achieve higher mean test accuracy than validation-guided adaptive control at identical sparsity and fine-tuning epochs on both SmallCNN benchmarks, while the unpruned \textit{Dense-extra} control further indicates that extended low-learning-rate optimization substantially improves accuracy on under-converged SmallCNN models; (2) activation-RMS scaling does not establish a clear accuracy advantage over pure scalar weight-magnitude scoring under either adaptive control or sparsity- and epoch-matched polynomial schedules; and (3) coupling an absolute validation cross-entropy margin ($\delta = 0.005$) with multiplicative step decay and frequent Adam restarts induces substantial seed-level instability in realized sparsity on ResNet-18 while incurring large epoch overhead from rejected rollback rounds. Promising directions for future work include relative or smoothed validation tolerances, continuous learning-rate schedules without per-block optimizer resets, matched-sparsity scoring ablations on larger architectures, hardware-aware structured sparsity benchmarks, and---as a separate research direction distinct from the heuristic evaluated here---biologically inspired local plasticity or homeostatic pruning rules.

\end{document}